\documentclass[journal]{IEEEtran}
\usepackage[T1]{fontenc}%
\usepackage{graphicx}
\usepackage{times}
\usepackage{helvet}
\usepackage{courier}
\usepackage{amsmath}
\usepackage{algorithm}
\usepackage{algorithmic}
\usepackage{csquotes}
\usepackage{color}
\usepackage{paralist}
\usepackage{amssymb}
\usepackage{indentfirst}
\usepackage{subfigure}
\usepackage{float}
\usepackage{multirow}
\usepackage{cite}
\usepackage{mathrsfs}

\usepackage{mathrsfs}
\usepackage{amsfonts}
\usepackage{todonotes}
\usepackage{pgfplots} %
\usepackage{epstopdf}
\usepackage{epsfig}
\pgfplotsset{compat=newest}
\usepackage{color}
\definecolor{forestgreen}{RGB}{0,139,69}

\usepackage{xcolor}
\definecolor{citecolor}{HTML}{0071bc}
\usepackage[colorlinks, linkcolor=red,  anchorcolor=blue, citecolor=citecolor]{hyperref}

\usepackage{xcolor}
\definecolor{SeaGreen4}{RGB}{0,205,102}
\definecolor{SlateBlue}{RGB}{106,90,205}
\definecolor{DarkRed}{RGB}{178,34,34}

\usepackage{textcomp,booktabs}
\usepackage{amssymb}%
\usepackage{pifont}%
\newcommand{\cmark}{\ding{51}}%

\usepackage{makecell}

\usepackage{colortbl}
\definecolor{mygray}{gray}{.9}
\definecolor{mypink}{rgb}{.99,.91,.95}
\definecolor{mycyan}{cmyk}{.3,0,0,0}

\begin{document}

\title{Knowledge Graph-Guided Distillation for Modality-Incomplete RGB-Event Pedestrian Attribute Recognition}

\author{Xiao Wang, \emph{Member, IEEE}, Jiarui Xu, Shiao Wang, Xue Wu, Jiandong Jin, Lan Chen*, Bo Jiang, Jin Tang

\thanks{$\bullet$ Xiao Wang, Jiarui Xu, Shiao Wang, Xue Wu, Bo Jiang and Jin Tang are with the School of Computer Science and Technology, Anhui University, Hefei 230601, China (email: \{xiaowang, jiangbo, tangjin\}@ahu.edu.cn, wsa1943230570@126.com, 17809185626@163.com, 19356127820@163.com).}
\thanks{$\bullet$ Jiandong Jin is with the School of Artificial Intelligence, Anhui University, Hefei 230601, China (email: jdjinahu@foxmail.com) }
\thanks{$\bullet$ Lan Chen is with the School of Electronic and Information Engineering, Anhui University, Hefei 230601, China. (email: chenlan@ahu.edu.cn)}
\thanks{* Corresponding author: Lan Chen}
}

\markboth{IEEE TRANSACTIONS ON CIRCUITS AND SYSTEMS FOR VIDEO TECHNOLOGY}
{Wang \MakeLowercase{\textit{et al.}}: Modality-Incomplete RGB-Event Pedestrian Attribute Recognition}

\maketitle

\begin{abstract}
RGB images capture color and texture, while event cameras record motion-induced changes in brightness. These complementary cues help identify pedestrian attributes, but existing fusion methods typically require both modalities at inference.
We study pedestrian attribute recognition when only one frame is available. In the Event-only setting, every sample provides an event frame. In the missing-modality setting, each sample provides either an RGB frame or an event frame.
We propose a knowledge graph-guided distillation method that transfers attribute information from paired observations to a single-branch student. The graph links each attribute to visual examples of pedestrians exhibiting it. During training, a teacher fuses paired RGB and event frames and retrieves similar examples from the graph for each attribute. Given only the available frame, the student learns to match the teacher's fused features, attribute-specific retrieval results, and attribute prediction scores.
At inference, the student runs independently and requires about half as many floating-point operations as the teacher. On EventPAR, it achieves instance F1 scores of 88.90\% with Event-only input and 89.29\% with missing modalities, outperforming all 15 publicly available baselines in both settings. On DukeMTMC-VID-Attribute with simulated events, our method ranks first with an equally weighted mean instance F1 of 74.82\% across the two settings.
The source code and pretrained models will be released on \url{https://github.com/Event-AHU/OpenPAR/tree/main/KDMI-PAR}.
\end{abstract}


\IEEEpeerreviewmaketitle

\section{Introduction}

\IEEEPARstart{P}{edestrian} Attribute Recognition (PAR) identifies predefined attributes of a person, such as clothing, carried objects, and activity, from an image or video~\cite{intro_PARSurvey,DeepMAR,intro_HydraPlus}. As multiple attributes may be associated with a single individual, this task is typically cast as a multi-label classification problem. In video analysis, pedestrian detection locates people in individual frames~\cite{intro_HOG,intro_CityPersons}, multi-object tracking links observations of the same person across frames~\cite{intro_DeepSORT,intro_ByteTrack}, and attribute recognition attaches human-readable descriptions of appearance and behavior to people and their tracks. These descriptions support cross-camera person re-identification~\cite{intro_AttrReID} and retrieval by attributes~\cite{intro_UPAR}. Without a reference photograph, a person can also be retrieved from a free-form description~\cite{intro_TextPersonSearch}. RGB-based methods have made substantial progress by learning related attributes jointly and extracting multiscale appearance features~\cite{DeepMAR,intro_HydraPlus}. However, conventional RGB cameras may fail to capture the details required for recognition under low-light conditions, strong illumination variations, or fast motion, making visual perception in such challenging scenarios an open problem.

Event cameras have recently gained growing attention within computer vision and multi-modal perception. They capture brightness changes asynchronously at the pixel level; their high temporal resolution and wide dynamic range enable new ways to observe pedestrians under challenging conditions~\cite{Event-cameras, Event-survey}. Meanwhile, the RGB cameras work well at capturing the color, texture, and static appearance. The fusion of these two sensors for more robust perception has been extensively investigated in object detection~\cite{intro_SODFormer, intro_BeyondDuality} and visual tracking~\cite{intro_VisEvent, intro_COESOT}, aiming to localize targets under varying illumination and fast motion. In human-centered vision, paired RGB-event data have also been exploited for cross-camera person re-identification~\cite{intro_EvReID} and human action recognition~\cite{intro_TSCFormer}. For pedestrian attribute recognition, Wang et al. constructed the paired EventPAR dataset and proposed OTN-RWKV, whose asymmetric RWKV fusion module combines RGB and event features for attribute prediction~\cite{kdpar_OTNRWKV}.
PFM-VEPAR subsequently built an external memory bank by clustering features from the training set separately for each attribute. It retrieves the resulting prototypes to enrich RGB and event features with global context across training examples, then fuses the two modalities to predict pedestrian attributes~\cite{kdpar_PFMVEPAR}. These studies establish benchmarks for RGB-event attribute recognition in which both sensor streams are available at inference.

\begin{figure*}[t]
\centering
\includegraphics[width=\textwidth]{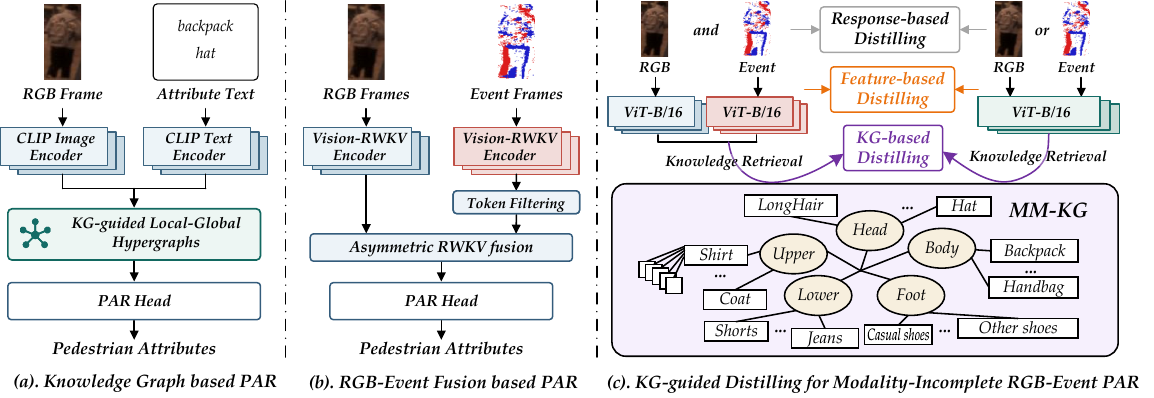}
\caption{
Comparison of knowledge graph-based PAR, RGB-event fusion for PAR, and our knowledge graph-guided distillation approach.
In more detail, (a) KGPAR~\protect\cite{kdpar_KGPAR} uses a local hypergraph to link image patches within body regions to attribute text. Its global hypergraph connects each attribute to images of pedestrians exhibiting it.
(b) OTN-RWKV~\protect\cite{kdpar_OTNRWKV} filters event tokens and fuses them with RGB tokens for recognition.
(c) In our framework,  the frozen teacher observes paired RGB and event frames, and a student fed with a single frame learns to match the teacher's visual features, attribute--exemplar graph retrievals, and attribute logits, where only the student encoder and attribute head are used during inference.}
\label{fig:rgb_event_paradigms}
\end{figure*}

PAR can use paired RGB and event frames during training even when only one modality is available at inference.
We study this modality-incomplete setting.
Multimodal models trained with complete inputs can lose accuracy when one modality is unavailable at inference~\cite{intro_MissingModality}.
For PAR, the evidence that remains depends on the attribute. Losing RGB removes direct evidence of clothing color and texture, and losing events reduces the temporal information available for recognizing motion~\cite{Event-cameras,Event-survey,kdpar_OTNRWKV}.
Knowledge distillation~\cite{KDNet} has been used for cross-modal visual learning~\cite{intro_CrossModalDistill} and event-only tracking~\cite{intro_HDETrack}, demonstrating that observations available only during training can supervise a single-input model.
Graph-based visual-semantic reasoning models dependencies among attribute groups~\cite{intro_PARVisualSemantic}, while knowledge graphs link attribute text to local appearance and visual context across pedestrian examples~\cite{kdpar_KGPAR}.
We bring these ideas together to teach a single-input model the attribute-specific knowledge available from paired observations.

We use a knowledge graph to guide distillation at multiple levels.
Figure~\ref{fig:rgb_event_paradigms}(c) illustrates our teacher-student design for this setting.
We first train a teacher on paired RGB and event frames. Its two visual branches encode the respective observations and combine appearance and motion cues to predict the attributes of the same pedestrian.
We then freeze the teacher and train a single-branch student using ground-truth attribute labels and three distillation objectives.
The student receives only the available frame and learns the teacher's fused visual representation through feature distillation.
The teacher and student also use their respective observations to retrieve visual exemplars from a shared graph that groups them by attribute. Retrieval distillation teaches the student which examples the teacher finds similar to the current pedestrian for each attribute.
At the output, response distillation aligns the scores that the two models assign to each attribute.
At inference, the student's visual encoder and attribute head suffice to predict multiple attributes from the available RGB or event frame.

To sum up, the main contributions of this work can be summarized as follows:

1). We formulate modality-incomplete RGB-event PAR and introduce a teacher-student framework for two input settings. The student always receives an event frame in one setting. For missing-modality testing, we use a precomputed random assignment to retain either the RGB frame or the event frame for each sample in the test subset.

2). We combine knowledge graph-guided exemplar retrieval with feature and response distillation. On EventPAR, the three objectives together yield higher instance F1 than any individual distillation objective in both settings.

3). We establish a common evaluation protocol on EventPAR, which contains real event recordings~\cite{kdpar_OTNRWKV}, and DukeMTMC-VID-Attribute with simulated events~\cite{kdpar_OTNRWKV,intro_VideoPAR}. We compare 15 publicly available methods under the same input conditions. The distilled student achieves the highest instance F1 in both EventPAR settings and outperforms the same student trained without distillation in both Duke settings. On Duke, its instance F1 averaged equally across the two settings ranks first at 74.82\%.

\section{Related Work}
\label{sec:related}

\subsection{Pedestrian Attribute Recognition}
Pedestrian attribute recognition (PAR) is a multi-label classification task with a predefined attribute vocabulary. It supports person retrieval and video surveillance analysis. Li \emph{et al.}~\cite{DeepMAR} studied two ways to learn these attributes. DeepSAR trains a separate binary classifier for each attribute. DeepMAR shares convolutional features across attributes and predicts them jointly, allowing related attributes to draw on the same visual cues. PAR benchmarks report both mean attribute accuracy (mA) and instance-level accuracy, precision, recall, and F1~\cite{DeepMAR,intro_PARSurvey}.

Recognizing pedestrian attributes requires local appearance cues and attention to viewpoint and to the correspondence between image regions and attribute descriptions. HydraPlus-Net feeds attention maps from several levels into different feature layers to capture fine local details and overall appearance at multiple scales~\cite{intro_HydraPlus}. PARFormer~\cite{kdpar_PARFormer} uses a multi-view contrastive loss to learn pedestrian representations across viewpoints and exploits viewpoint information for attribute recognition on PETA~\cite{rel_PETA}, RAP~\cite{rel_RAP}, and PA-100K~\cite{intro_HydraPlus}. Vision-language models align pedestrian images with attribute text. PromptPAR~\cite{kdpar_PromptPAR} uses CLIP to encode the images and descriptions and a multimodal Transformer to fuse them. During prompt tuning, both CLIP and the fusion Transformer are frozen. Only the prompt vectors and classification heads are updated. OTN-RWKV~\cite{kdpar_OTNRWKV} extends PAR to paired RGB and event inputs with an asymmetric fusion network based on RWKV~\cite{rel_RWKV}.

RGB-event fusion methods generally use both sensor streams during training and inference. Sensor failure, interrupted synchronization, or limited bandwidth can leave one stream unavailable. Studies of multimodal Transformers show that a missing input can reduce recognition performance and that the size of the loss depends on the fusion strategy and dataset~\cite{intro_MissingModality}. We study RGB-event PAR when the model must predict attributes with either RGB or events missing.

\subsection{RGB-Event Visual Perception}
Event cameras record pixelwise changes in log intensity asynchronously~\cite{Event-cameras}. High temporal resolution and wide dynamic range help capture fast motion despite sparsity and noise~\cite{Event-survey}. Events-to-Video reconstructs intensity video from events with a recurrent network~\cite{Events-to-video}. RGB--event fusion supports super-resolution~\cite{rel_DCFusion}, motion deblurring~\cite{rel_EFNet}, semantic segmentation~\cite{rel_CMX}, and detection~\cite{intro_SODFormer,intro_BeyondDuality}. These RGB-event fusion methods require observations of the same scene from both sensors. When a sensor fails or the streams fall out of sync, a model that expects both inputs loses some of the evidence available during training~\cite{intro_MissingModality}. This gap has motivated cross-modal distillation for event-based visual tracking~\cite{intro_HDETrack}. We use the same complementarity during training to teach a PAR student that will observe only one modality at inference.

\subsection{Knowledge Graphs and Knowledge Distillation}
Distillation transfers temperature-smoothed class probabilities~\cite{KDNet}, intermediate features~\cite{FitNets}, or inter-sample distances and angles~\cite{rel_RKD}. Using paired inputs, Gupta \emph{et al.} transferred representations from labeled RGB images to models trained on unlabeled depth or optical flow~\cite{intro_CrossModalDistill}. Liu \emph{et al.}~\cite{rel_PedestrianDetectionKD} used an RGB--thermal teacher to supervise an RGB-only pedestrian detector at the feature, detection, and segmentation levels. For oriented object detection, Xi \emph{et al.}~\cite{rel_CMKDNet} transferred features and relations among objects from a visible--infrared teacher to a student with one modality missing. Single-sensor PAR requires learning multiple attributes per pedestrian. Knowledge graphs encode typed relations between entities~\cite{Ji_2022}. For zero-shot recognition, graphs transfer knowledge from seen classes to build classifiers for unseen ones~\cite{rel_ZSKG}. PAR graphs model attribute-group dependencies~\cite{intro_PARVisualSemantic}, and hypergraphs link body regions, attribute text, and examples across images~\cite{kdpar_KGPAR}. We link attributes to positive visual exemplars for a single-input student to retrieve.

\section{Methodology}
\label{sec:method}

\begin{figure*}[t]
\centering
\includegraphics[width=0.95\textwidth]{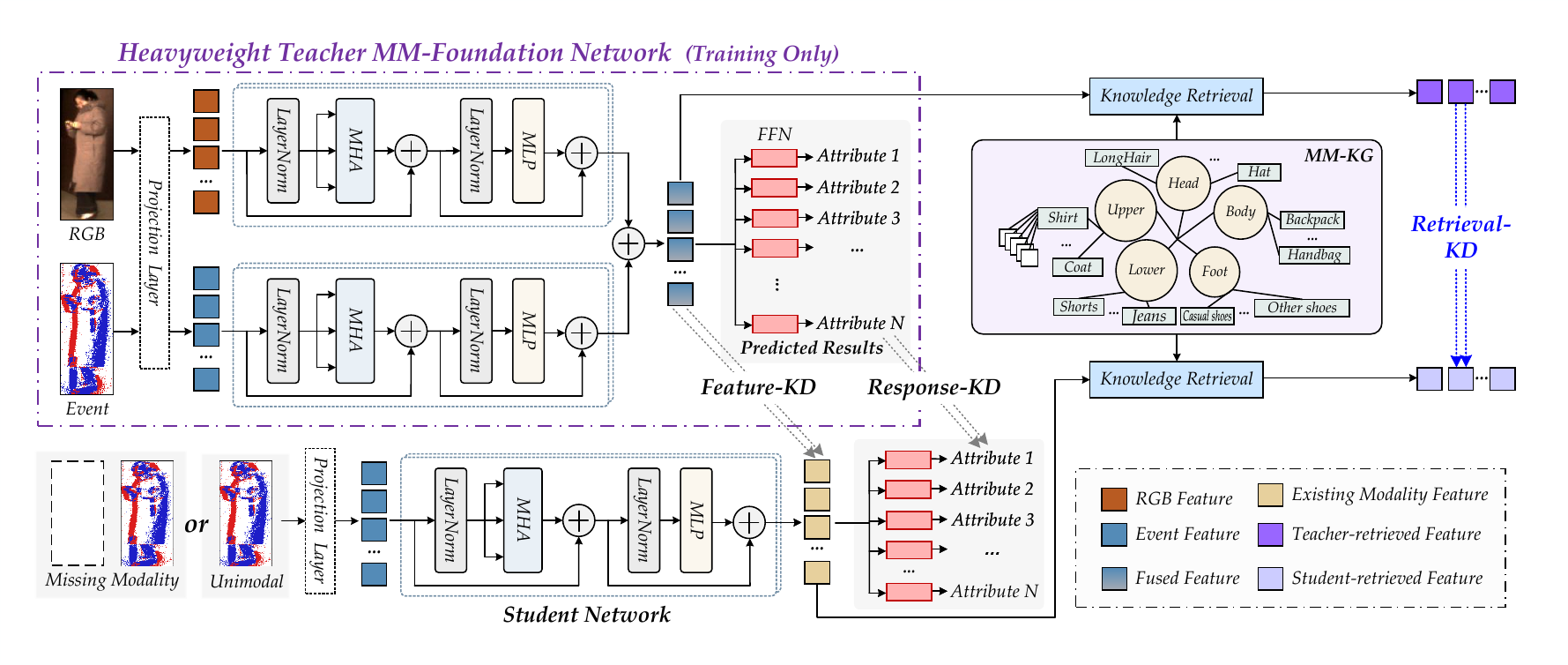}
\caption{Knowledge graph-guided distillation for RGB-event pedestrian attribute recognition. The teacher's two encoders (top) learn separate parameters. Their RGB and event tokens are added at matching token indices. The student (bottom) receives one visible frame and learns the teacher's fused features, per-attribute exemplar retrieval, and classification responses. At inference, the student predicts the attributes on its own.}
\label{framework}
\end{figure*}

\subsection{Input Representation}
An event camera reports asynchronous changes in log intensity. Each event $e_j=(u_j,v_j,t_j,p_j)$ in the stream $\mathcal{E}=\{e_j\}_{j=1}^{J}$ specifies pixel coordinates, timestamp, and polarity. Positive and negative events mark threshold increases and decreases in log intensity, respectively~\cite{Event-cameras}. EventPAR~\cite{kdpar_OTNRWKV} accumulates events by pixel over each RGB exposure to form a time-aligned event frame. We use the released frame pairs.

We train the teacher on aligned pairs and freeze it for distillation (Fig.~\ref{framework}). On EventPAR, we use the third frame pair in filename order for each sample. We train a student for each input setting. The Event-only student always sees the event frame. For missing modalities, a precomputed random assignment specifies one visible modality per sample and defines the test subset. Each test sample thus retains its assigned modality across evaluations.

Let $x_R$ and $x_E$ denote the RGB and event frames and $x_v\in\{x_R,x_E\}$ the visible frame. We read both modalities as three-channel images and resize them to $256\times128$ pixels (height by width). A grid of $16$ rows and $8$ columns of nonoverlapping $16\times16$ patches yields 128 tokens after linear projection to $D=768$ channels. We prepend a class token and add learned positional embeddings, giving $L_{\mathrm{tok}}=129$ tokens.

\subsection{Teacher and Student Backbones}
The teacher uses independent ViT-B/16 encoders~\cite{rel_ViT}, $E_R$ for RGB and $E_E$ for events, with the same patch grid. Elementwise addition of corresponding output tokens gives $F^T$ for the teacher's attribute head. Layer normalization $\mathrm{LN}_T$ yields $H^T$ for feature distillation and graph retrieval. The student uses one ViT-B/16, $E_S$, and layer normalization $\mathrm{LN}_S$ to encode the visible frame for prediction and distillation. The resulting sequences are
\begin{equation}
\begin{aligned}
    F^T &= E_R(x_R) + E_E(x_E),\\
    H^T &= \mathrm{LN}_T(F^T), \qquad
    H^S = \mathrm{LN}_S(E_S(x_v)).
\end{aligned}
\label{eq:fused-representations}
\end{equation}
Matching token and channel dimensions allow direct feature alignment. The missing-modality student uses the same encoder and head for either visible modality. Each attribute has a linear predictor that maps its corresponding token to a scalar. Concatenation and per-attribute batch normalization yield the classification logits.

\subsection{Hierarchical Knowledge Distillation}
In addition to attribute labels, the student learns from the teacher's exemplar retrievals, fused features, and attribute scores through the three objectives below. At inference it predicts attributes from the visible frame alone.

\subsubsection{Knowledge Graph-Guided Distillation}
Each attribute node links to positive training examples. EventPAR exemplars carry front, back, or side view labels. For \emph{backpack}, both networks compare the pedestrian with exemplars across views, allowing the student to learn which examples the teacher finds similar using both modalities. The token tensor $B_{ak}$ of exemplar $k$ for attribute $a$ follows the query's token order.

For each of EventPAR's 50 attributes, we select ten positive RGB frames and ten positive event frames from the official training split, using 1,000 distinct training samples overall. Each slot holds features from one frame, indexed by training sample identifier, modality, and frame path. A frozen pretrained ViT-B/16 encodes each exemplar. For local attributes, we zero patch features outside the assigned region, retaining head patches for \emph{hat} and torso patches for \emph{backpack}. Full-body attributes retain every patch, and all attributes retain the class token.

Teacher and student query the same fixed bank separately with $Q\in\{H^T,H^S\}$. For the query and exemplar vectors $Q_n$ and $B_{ak,n}$ at position $n$, we average cosine similarity over all $L_{\mathrm{tok}}$ tokens, counting masked positions as zero,
\begin{equation}
s_{ak}(Q)=\frac{1}{L_{\mathrm{tok}}}\sum_{n=1}^{L_{\mathrm{tok}}}\cos\!\left(Q_n,B_{ak,n}\right).
\label{eq:exemplar-score}
\end{equation}
These attribute-wise scores let the same pedestrian retrieve different exemplars for \emph{hat} and \emph{backpack}.

Consider the EventPAR reference configurations, denoted by E (Event-only) and M (missing modality). Let $N$ be the number of attributes and $K_a$ the number of exemplars for attribute $a$. The Event-only student learns the teacher's relative scores by matching all exemplar scores. For one pedestrian, we take the mean squared error (MSE) within each attribute and then average over attributes,
\begin{equation}
\mathcal{L}_{\mathrm{ret}}^{\mathrm{E}}
=\frac{1}{N}\sum_{a=1}^{N}\frac{1}{K_a}\sum_{k=1}^{K_a}
  \bigl(s_{ak}(H^S)-s_{ak}(H^T)\bigr)^2 .
\label{eq:event-retrieval-loss}
\end{equation}

For missing modalities, the teacher takes the full token tensor of the top-scoring exemplar in slot $k_a^\ast$ as its target prototype $P_a^T$,
\begin{equation}
 k_a^\ast=\arg\max_{1\leq k\leq K_a}s_{ak}(H^T),
 \qquad P_a^T=B_{a,k_a^\ast}.
\label{eq:teacher-prototype}
\end{equation}
The student applies a softmax at temperature $\tau=1$ to the scores in Eq.~\eqref{eq:exemplar-score} within each attribute and averages the exemplars using the resulting weights,
\begin{equation}
\begin{aligned}
 P_a^{S} &= \sum_{k=1}^{K_a}\alpha_{ak}B_{ak},\\
 \alpha_{ak} &= \frac{\exp\!\left(s_{ak}(H^{S})/\tau\right)}
 {\sum_{j=1}^{K_a}\exp\!\left(s_{aj}(H^{S})/\tau\right)} .
\end{aligned}
\label{eq:retrieved-prototype}
\end{equation}
We match the prototypes by their mean absolute difference ($L_1$) over all attributes, tokens, and channels,
\begin{equation}
\mathcal{L}_{\mathrm{ret}}^{\mathrm{M}}
=\frac{1}{N L_{\mathrm{tok}} D}\sum_{a=1}^{N}\sum_{n=1}^{L_{\mathrm{tok}}}\sum_{d=1}^{D}
 \bigl|P_{a,n,d}^{S}-P_{a,n,d}^{T}\bigr|.
\label{eq:missing-retrieval-loss}
\end{equation}
The weighted prototype supplies a gradient to the student even when several exemplars score similarly.

\subsubsection{Feature-Level Distillation}
The student learns the fused representation by matching normalized tokens at corresponding positions. For one pedestrian, its MSE over all tokens and channels is
\begin{subequations}\label{eq:feature-response}
\begin{equation}
\mathcal{L}_{\mathrm{fea}}=\frac{1}{L_{\mathrm{tok}}D}\lVert H^S-H^T\rVert_F^2 .
\label{eq:feature-distillation}
\end{equation}

\subsubsection{Response-Level Distillation}
On EventPAR, we match the student logit $z_a^S$ to the teacher logit $z_a^T$ for attribute $a$ with a penalty $\rho$, using smooth $L_1$ for Event-only input and MSE for missing modalities. The response loss for one pedestrian is
\begin{equation}
\mathcal{L}_{\mathrm{res}}=\frac{1}{N}\sum_{a=1}^{N}\rho(z_a^S-z_a^T).
\label{eq:response-distillation}
\end{equation}
\end{subequations}

To account for class imbalance, $\mathcal{L}_{\mathrm{sup}}$ uses binary cross-entropy weighted by each attribute's positive frequency in training. Averaging all terms over the minibatch, the student minimizes
\begin{equation}
 \mathcal{L}=\mathcal{L}_{\mathrm{sup}}+
 w_f\mathcal{L}_{\mathrm{fea}}+
 w_{\mathrm{ret}}\mathcal{L}_{\mathrm{ret}}+
 w_r\mathcal{L}_{\mathrm{res}} .
\label{eq:student-objective}
\end{equation}
Label supervision has unit weight. On EventPAR, the feature, retrieval, and response weights $(w_f,w_{\mathrm{ret}},w_r)$ are $(1000,1000,5)$ for Event-only input and $(1000,0.1,0.2)$ for missing modalities. Section~\ref{sec:implementation} gives the training settings. The teacher and bank stay fixed during student training. At inference, a single student pass on the visible frame and a sigmoid per logit give the attribute probabilities.

\section{Experiments}
\label{sec:experiments}

\subsection{Dataset and Evaluation Protocol}

We evaluate on EventPAR~\cite{kdpar_OTNRWKV} and DukeMTMC-VID-Attribute~\cite{kdpar_OTNRWKV,intro_VideoPAR}. EventPAR contains 100,000 paired RGB and event samples recorded with real sensors. Each sample has 50 binary pedestrian attributes covering appearance, clothing, carried objects, actions, and emotions. We use the fixed split of 90,000 training and 10,000 test samples. DukeMTMC-VID-Attribute originally provided attribute annotations for RGB pedestrian videos. We follow the RGB-event protocol used by OTN-RWKV and pair the simulated event frames with their corresponding RGB frames~\cite{kdpar_OTNRWKV}. It has 36 binary attributes per track, with 2,196 training and 2,636 test tracks.

\textbf{Sensor availability.} The Event-only student receives only event frames during training and testing. The missing-modality student trains on a single input per sample, with the visible modality fixed in advance. For each dataset, we generate and save a random assignment table before evaluation. The missing-modality test subset retains every sample and its attribute labels from the original test set. Each sample provides only the RGB frame or the event frame specified in the table. All methods use the same assignments every time they evaluate on that subset. We use the subscript ``miss'' on the dataset name to denote this subset.

On EventPAR, we use the third event frame in filename order. EventPAR\textsubscript{miss} contains all 10,000 test samples, of which 4,996 provide only an RGB frame and 5,004 provide only an event frame. On Duke, we randomly sample one time-aligned frame pair per track in each training epoch and keep the visible modality fixed for that track. At test time, all methods use the midpoint of the paired frames in filename order, taking the later of the two middle frames for even-length tracks. DukeMTMC-VID-Attribute\textsubscript{miss} (abbreviated Duke\textsubscript{miss}) contains all 2,636 test tracks, with 1,318 RGB-visible and 1,318 event-visible tracks. On both datasets, the teacher sees the paired inputs during distillation and only the student runs at inference.

\textbf{Model selection.} For the fully distilled students and all public comparison methods, we select the epoch with the highest unrounded instance F1 on the test set, taking the earliest epoch in a tie. We report mean attribute accuracy (mA), instance accuracy (Acc), precision, recall, and F1 from the same epoch. All five metrics are expressed as percentages.

\subsection{Implementation Details}\label{sec:implementation}

\textbf{Environment and preprocessing.} We train the teacher and students in FP32 on a single NVIDIA GeForce RTX 3090 (24~GiB), using Ubuntu 20.04.6 LTS, Python 3.9.19, and PyTorch 2.6.0 with CUDA 12.4. We resize RGB and event frames to $256\times128$ pixels and normalize each channel with mean and standard deviation 0.5. During training, we apply random crops and flip frames horizontally with probability 0.5. On EventPAR, we pad all four sides by 10 pixels before cropping. At test time we apply only resizing and normalization.

\textbf{Experimental settings.} We train the teacher for 60 epochs, freeze it, and distill each student for 100 epochs. Both use SGD with batch size 64, momentum 0.9, and weight decay $10^{-4}$. We use seed 605 and a base learning rate of 0.004, with five warmup epochs followed by cosine decay. The student uses the first 11 ViT-B/16 blocks, each with 12 attention heads. The EventPAR baselines without distillation train for 60 epochs. Each EventPAR input setting has its own full-distillation reference configuration. We fix the loss functions when varying the weights (Table~\ref{tab:distill_weights}) and fix the weights when varying the loss functions (Table~\ref{tab:distill_distance}). On Duke, we use the same two input settings, knowledge graph construction procedure, and hierarchical distillation framework as on EventPAR. For each selected training track, we take the third frame in filename order from the assigned modality, yielding 642 exemplars. In each training epoch, we randomly sample one synchronized frame pair per track. At test time, the Event-only student receives the midpoint event frame. The missing-modality student receives the RGB or event frame at that position according to the fixed assignment table. Both students use MSE, $L_1$, and smooth $L_1$ for feature, retrieval, and response distillation, respectively. For retrieval, the Event-only student matches exemplar scores, and the missing-modality student matches exemplar prototypes. Their respective loss weights $(w_f,w_{\mathrm{ret}},w_r)$ are $(1000,100,60)$ and $(1000,30,52.5)$. Each comparison method trains for 100 epochs with its original supervised objective. For two-branch models, we set the missing input to zero after normalization. An attribute is positive if its predicted probability exceeds 0.45. At batch size one, we compute FPS from the median of 30 synchronized forward passes after 10 warmup passes. For missing modalities, we report the lower of the RGB-visible and event-visible frame rates. For Table~\ref{tab:teacher_student_efficiency}, we time all three models on the same physical GPU.

\subsection{Comparison on EventPAR}

\textbf{Event-only input.} Our student surpasses all 15 public baselines in instance F1 (88.90\%), accuracy, and precision from one event frame (Table~\ref{tab:eventpar_event_comparison}). Gains of 0.85 F1 and 1.32 mA points over the undistilled student demonstrate both the transfer of attribute cues from paired observations and our method's effectiveness for Event-only PAR.

\providecommand{\PARcode}[1]{\href{#1}{\textcolor{magenta}{URL}}}
\newsavebox{\PARcomparisonbox}

\begin{table*}[t]
\centering
\caption{Recognition performance and computational cost on EventPAR with a single event frame.}
\label{tab:eventpar_event_comparison}
\footnotesize
\setlength{\tabcolsep}{2.5pt}
\renewcommand{\arraystretch}{1.12}
\begin{lrbox}{\PARcomparisonbox}
\begin{tabular}{l|cc|ccccc|ccccc}
\toprule
\rowcolor{gray!8}
\textbf{Methods} & \textbf{Publish} & \textbf{Code} &
\textbf{mA} & \textbf{Acc} & \textbf{Prec} & \textbf{Recall} & \textbf{F1} &
\textbf{FPS} &
\makecell{\textbf{Params}\\(M)} &
\makecell{\textbf{FLOPs}\\(G)} & \makecell{\textbf{Size}\\(MB)} &
\makecell{\textbf{Train mem.}\\(MB)} \\
\midrule
RethinkingPAR~\cite{kdpar_RethinkingPAR} & arXiv'21 & \PARcode{https://github.com/valencebond/Rethinking_of_PAR} & 86.98 & 82.77 & 86.72 & 89.44 & 87.88 & 231.86 & 23.61 & 8.01 & 94.76 & 5849.74 \\
VTB~\cite{kdpar_VTB} & TCSVT'22 & \PARcode{https://github.com/cxh0519/VTB} & 86.10 & 83.72 & 88.30 & 88.84 & 88.42 & 143.25 & 87.15 & 23.50 & 348.83 & 6738.49 \\
Label2Label~\cite{kdpar_Label2Label} & ECCV'22 & \PARcode{https://github.com/Li-Wanhua/Label2Label} & 86.38 & 82.11 & 86.36 & 88.93 & 87.44 & 68.78 & 217.33 & 27.35 & 870.07 & 5885.36 \\
HAP~\cite{kdpar_HAP} & NeurIPS'23 & \PARcode{https://github.com/junkunyuan/HAP} & 86.64 & 83.31 & 87.28 & 89.44 & 88.17 & 218.91 & 85.83 & 34.39 & 343.40 & 2551.37 \\
PARFormer~\cite{kdpar_PARFormer} & TCSVT'24 & \PARcode{https://github.com/xwf199/PARFormer} & 87.11 & 83.94 & 88.06 & 89.39 & 88.56 & 70.86 & 89.36 & 30.88 & 359.18 & 8476.72 \\
FRDL+GOAT~\cite{kdpar_FRDLGOAT} & ICML'24 & \PARcode{https://github.com/SDret/Pedestrian-Attribute-Recognition-as-Label-balanced-Multi-label-Learning} & 82.82 & 82.81 & 87.98 & 88.18 & 87.91 & 79.32 & 140.25 & 30.19 & 561.61 & 17112.96 \\
VTB-PLIP~\cite{kdpar_VTB,kdpar_PLIP} & NeurIPS'24 & \PARcode{https://github.com/Zplusdragon/PLIP} & 84.78 & 82.41 & 87.47 & 88.10 & 87.61 & 145.79 & 45.48 & 8.37 & 182.44 & 4812.90 \\
MambaPAR~\cite{kdpar_MambaPAR} & arXiv'24 & \PARcode{https://github.com/Event-AHU/OpenPAR/tree/main/MambaPAR_Empirical_Study} & 84.74 & 82.47 & 87.46 & 88.16 & 87.64 & 15.06 & 163.03 & 103.17 & 652.40 & 11649.78 \\
PromptPAR~\cite{kdpar_PromptPAR} & TCSVT'25 & \PARcode{https://github.com/Event-AHU/OpenPAR/tree/main/PromptPAR} & 86.37 & 82.16 & 86.52 & 88.87 & 87.49 & 21.95 & 438.54 & 895.92 & 975.97 & 8014.89 \\
AAPAR~\cite{kdpar_AAPAR} & TBIOM'25 & \PARcode{https://github.com/lixusky/AAPAR} & \textbf{87.67} & 81.90 & 85.21 & \textbf{90.07} & 87.34 & 14.37 & 443.75 & 866.49 & 1775.30 & 6852.72 \\
KGPAR~\cite{kdpar_KGPAR} & arXiv'25 & \PARcode{https://github.com/Event-AHU/OpenPAR/tree/main/KGPAR} & 85.96 & 82.17 & 86.31 & 89.14 & 87.51 & 34.28 & 440.90 & 209.94 & 987.10 & 7623.61 \\
OTN-RWKV~\cite{kdpar_OTNRWKV} & CVPR'26 & \PARcode{https://github.com/Event-AHU/OpenPAR/tree/main/EventPAR_Benchmark} & 87.14 & 83.71 & 88.27 & 88.87 & 88.41 & 28.60 & 306.73 & 57.60 & 1227.50 & 8533.70 \\
SequencePAR~\cite{kdpar_SequencePAR} & PR'26 & \PARcode{https://github.com/Event-AHU/OpenPAR/tree/main/SequencePAR} & 78.82 & 69.77 & 72.99 & 88.66 & 79.61 & 3.45 & 465.52 & 366.19 & 1862.31 & 16079.90 \\
UniPAR~\cite{kdpar_UniPAR} & IET CV'26 & \PARcode{https://github.com/Event-AHU/OpenPAR/tree/main/UniPAR} & 75.81 & 73.53 & 80.62 & 83.79 & 81.90 & 143.60 & 88.52 & 47.45 & 354.47 & 2371.83 \\
PFM-VEPAR~\cite{kdpar_PFMVEPAR} & PR'26 & \PARcode{https://github.com/Event-AHU/OpenPAR/tree/main/PFM-VEPAR} & 75.16 & 72.50 & 79.83 & 82.68 & 80.98 & 111.93 & 118.69 & 75.54 & 476.09 & 4624.29 \\
\midrule
Ours (\textit{w/o} KD) & - & - & 85.73 & 83.11 & 87.91 & 88.52 & 88.05 & 155.98 & 86.55 & 20.80 & 346.31 & 5937.38 \\
Ours (\textit{w/} KD) & - & - & 87.05 & \textbf{84.53} & \textbf{88.94} & 89.15 & \textbf{88.90} & 156.45 & 86.55 & 20.80 & 346.30 & 7531.80 \\
\bottomrule
\end{tabular}
\end{lrbox}
\usebox{\PARcomparisonbox}
\end{table*}

\textbf{Missing modalities.} Our student leads the public baselines in mA, instance accuracy, precision, and F1 (89.29\%) on the fixed EventPAR\textsubscript{miss} subset (Table~\ref{tab:eventpar_missing_comparison}). Gains of 1.93 mA and 0.82 F1 points over the undistilled student show that one encoder benefits from paired supervision across visible sensors, confirming our method's effectiveness for modality-incomplete PAR.

\begin{table*}[t]
\centering
\caption{Recognition performance and computational cost on the missing-modality test subset EventPAR\textsubscript{miss}.}
\label{tab:eventpar_missing_comparison}
\footnotesize
\setlength{\tabcolsep}{2.5pt}
\renewcommand{\arraystretch}{1.12}
\begin{lrbox}{\PARcomparisonbox}
\begin{tabular}{l|cc|ccccc|ccccc}
\toprule
\rowcolor{gray!8}
\textbf{Methods} & \textbf{Publish} & \textbf{Code} &
\textbf{mA} & \textbf{Acc} & \textbf{Prec} & \textbf{Recall} & \textbf{F1} &
\textbf{FPS} & \makecell{\textbf{Params}\\(M)} &
\makecell{\textbf{FLOPs}\\(G)} & \makecell{\textbf{Size}\\(MB)} &
\makecell{\textbf{Train mem.}\\(MB)} \\
\midrule
RethinkingPAR~\cite{kdpar_RethinkingPAR} & arXiv'21 & \PARcode{https://github.com/valencebond/Rethinking_of_PAR} & 87.45 & 83.43 & 87.25 & 89.71 & 88.29 & 230.95 & 23.61 & 8.01 & 94.76 & 5849.74 \\
VTB~\cite{kdpar_VTB} & TCSVT'22 & \PARcode{https://github.com/cxh0519/VTB} & 87.09 & 84.28 & 88.66 & 89.20 & 88.78 & 118.86 & 87.15 & 23.50 & 348.83 & 6762.28 \\
Label2Label~\cite{kdpar_Label2Label} & ECCV'22 & \PARcode{https://github.com/Li-Wanhua/Label2Label} & 87.19 & 82.59 & 86.74 & 89.14 & 87.74 & 63.58 & 217.33 & 27.35 & 870.07 & 5904.23 \\
HAP~\cite{kdpar_HAP} & NeurIPS'23 & \PARcode{https://github.com/junkunyuan/HAP} & 88.40 & 84.07 & 87.63 & 90.07 & 88.66 & 174.73 & 85.83 & 34.39 & 343.40 & 2559.77 \\
PARFormer~\cite{kdpar_PARFormer} & TCSVT'24 & \PARcode{https://github.com/xwf199/PARFormer} & 88.39 & 84.51 & 88.29 & 89.88 & 88.92 & 58.06 & 89.36 & 30.88 & 359.18 & 8496.38 \\
FRDL+GOAT~\cite{kdpar_FRDLGOAT} & ICML'24 & \PARcode{https://github.com/SDret/Pedestrian-Attribute-Recognition-as-Label-balanced-Multi-label-Learning} & 84.10 & 83.50 & 88.26 & 88.72 & 88.33 & 66.13 & 140.25 & 30.19 & 561.61 & 17112.96 \\
VTB-PLIP~\cite{kdpar_VTB,kdpar_PLIP} & NeurIPS'24 & \PARcode{https://github.com/Zplusdragon/PLIP} & 85.97 & 83.23 & 87.89 & 88.65 & 88.11 & 115.83 & 45.48 & 8.37 & 182.44 & 4838.06 \\
MambaPAR~\cite{kdpar_MambaPAR} & arXiv'24 & \PARcode{https://github.com/Event-AHU/OpenPAR/tree/main/MambaPAR_Empirical_Study} & 85.66 & 82.98 & 87.80 & 88.47 & 87.97 & 16.69 & 163.03 & 103.17 & 395.39 & 11026.48 \\
PromptPAR~\cite{kdpar_PromptPAR} & TCSVT'25 & \PARcode{https://github.com/Event-AHU/OpenPAR/tree/main/PromptPAR} & 87.56 & 82.98 & 87.56 & 88.80 & 88.00 & 19.65 & 438.54 & 895.92 & 975.97 & 8013.78 \\
AAPAR~\cite{kdpar_AAPAR} & TBIOM'25 & \PARcode{https://github.com/lixusky/AAPAR} & 88.82 & 82.68 & 85.85 & \textbf{90.33} & 87.83 & 14.25 & 443.75 & 866.49 & 1775.30 & 6855.29 \\
KGPAR~\cite{kdpar_KGPAR} & arXiv'25 & \PARcode{https://github.com/Event-AHU/OpenPAR/tree/main/KGPAR} & 87.45 & 82.91 & 86.82 & 89.50 & 87.97 & 28.76 & 440.90 & 209.94 & 987.10 & 7623.20 \\
OTN-RWKV~\cite{kdpar_OTNRWKV} & CVPR'26 & \PARcode{https://github.com/Event-AHU/OpenPAR/tree/main/EventPAR_Benchmark} & 86.02 & 83.68 & 88.53 & 88.58 & 88.40 & 23.97 & 306.73 & 57.60 & 1227.50 & 8532.39 \\
SequencePAR~\cite{kdpar_SequencePAR} & PR'26 & \PARcode{https://github.com/Event-AHU/OpenPAR/tree/main/SequencePAR} & 78.69 & 71.26 & 74.36 & 89.27 & 80.65 & 3.47 & 465.52 & 366.19 & 1862.31 & 16096.78 \\
UniPAR~\cite{kdpar_UniPAR} & IET CV'26 & \PARcode{https://github.com/Event-AHU/OpenPAR/tree/main/UniPAR} & 81.07 & 77.71 & 83.78 & 85.85 & 84.57 & 121.95 & 88.52 & 47.45 & 354.47 & 2374.66 \\
PFM-VEPAR~\cite{kdpar_PFMVEPAR} & PR'26 & \PARcode{https://github.com/Event-AHU/OpenPAR/tree/main/PFM-VEPAR} & 79.85 & 77.69 & 83.77 & 85.32 & 84.33 & 94.77 & 118.23 & 73.79 & 474.27 & 4623.98 \\
\midrule
Ours (\textit{w/o} KD) & - & - & 86.99 & 83.81 & 88.43 & 88.82 & 88.47 & 134.05 & 87.14 & 20.80 & 348.67 & 3315.20 \\
Ours (\textit{w/} KD) & - & - & \textbf{88.92} & \textbf{85.13} & \textbf{89.22} & 89.63 & \textbf{89.29} & 130.11 & 86.55 & 20.80 & 346.30 & 14981.93 \\
\bottomrule
\end{tabular}
\end{lrbox}
\usebox{\PARcomparisonbox}
\end{table*}

\subsection{Efficiency Analysis}
Our method surpasses all 15 public baselines in instance F1 in both settings (Tables~\ref{tab:eventpar_event_comparison} and~\ref{tab:eventpar_missing_comparison}). Only two baselines run faster and only two need fewer FLOPs. Our method is substantially more efficient than PARFormer, the highest-F1 public baseline.

The student uses about half the teacher's parameters, FLOPs, and weight storage (Table~\ref{tab:teacher_student_efficiency}). On the same RTX 3090, the teacher runs at 93.20~FPS. The Event-only and missing-modality students reach 163.27 and 135.32~FPS, up 75.2\% and 45.2\%, respectively. Training memory includes the teacher and retrieval bank. Deployment needs only 346.30~MB of student weights. The corresponding students trail the paired teacher by just 1.36 and 0.98 F1 points. Taken together, these results show that distillation transfers the teacher's recognition ability to a student operating with a missing modality while balancing accuracy and computational cost.

\begin{table*}[t]
\centering
\caption{Computational cost of the paired-input teacher and the distilled students on EventPAR.}
\label{tab:teacher_student_efficiency}
\footnotesize
\setlength{\tabcolsep}{6pt}
\renewcommand{\arraystretch}{1.12}
\begin{tabular}{@{}llrrrrr@{}}
\toprule
\rowcolor{gray!8}
\textbf{Model} & \textbf{Inference input} & \textbf{FPS} & \makecell{\textbf{Parameters}\\\textbf{(M)}} & \makecell{\textbf{FLOPs}\\\textbf{(G)}} & \makecell{\textbf{Weight size}\\\textbf{(MB)}} & \makecell{\textbf{Peak training}\\\textbf{memory (MB)}} \\
\midrule
Teacher & RGB + Event & 93.20 & 173.07 & 41.61 & 692.42 & 11\,658.85 \\
Distilled student & Event only & \textbf{163.27} & \textbf{86.55} & \textbf{20.80} & \textbf{346.30} & \textbf{7\,531.80} \\
Distilled student & RGB or Event & 135.32 & \textbf{86.55} & \textbf{20.80} & \textbf{346.30} & 14\,981.93 \\
\bottomrule
\end{tabular}
\end{table*}

\subsection{Comparison on DukeMTMC-VID-Attribute}

With one midpoint frame per Duke test track, distillation improves instance F1 by 5.28 percentage points with Event-only input and 4.32 points on Duke\textsubscript{miss} (Table~\ref{tab:duke_midpoint_comparison}). Our Event-only student ranks first at 73.05\%. On Duke\textsubscript{miss}, our student achieves 76.59\%, ahead of SequencePAR (76.40\%) and behind only KGPAR, AAPAR, and PromptPAR. The equally weighted mean of the two unrounded F1 scores is 74.82\%, the highest among all methods. These gains show that paired supervision remains effective with simulated events, supporting the generalizability and stability of our method.

\begin{table*}[t]
\centering
\caption{Recognition performance (\%) on DukeMTMC-VID-Attribute using the midpoint frame of each test track.}
\label{tab:duke_midpoint_comparison}
\footnotesize
\setlength{\tabcolsep}{4pt}
\renewcommand{\arraystretch}{1.12}
\begin{tabular}{l|ccccc|ccccc}
\toprule
\rowcolor{gray!8}
\textbf{Method} & \multicolumn{5}{c|}{\textbf{Event only}} & \multicolumn{5}{c}{\textbf{Missing modality (Duke\textsubscript{miss})}} \\
\rowcolor{gray!8}
 & \textbf{mA} & \textbf{Acc} & \textbf{Prec} & \textbf{Recall} & \textbf{F1}
 & \textbf{mA} & \textbf{Acc} & \textbf{Prec} & \textbf{Recall} & \textbf{F1} \\
\midrule
RethinkingPAR~\cite{kdpar_RethinkingPAR} & 58.22 & 46.09 & 61.04 & 62.50 & 60.89 & 61.16 & 51.16 & 63.90 & 69.01 & 65.49 \\
VTB~\cite{kdpar_VTB} & 63.25 & 54.99 & 66.95 & 72.46 & 68.78 & 66.47 & 58.33 & 70.51 & 73.92 & 71.40 \\
Label2Label~\cite{kdpar_Label2Label} & 61.37 & 53.85 & 65.88 & 71.57 & 67.80 & 69.58 & 62.90 & 72.73 & 78.84 & 75.00 \\
HAP~\cite{kdpar_HAP} & 63.60 & 54.71 & 66.39 & 72.56 & 68.59 & 68.96 & 62.22 & 72.23 & 78.66 & 74.64 \\
PARFormer~\cite{kdpar_PARFormer} & 65.18 & 57.71 & 65.75 & \textbf{79.25} & 71.12 & 71.25 & 64.16 & 72.31 & 81.75 & 76.14 \\
FRDL+GOAT~\cite{kdpar_FRDLGOAT} & 56.56 & 51.32 & 68.21 & 65.40 & 65.63 & 60.43 & 56.34 & 70.56 & 71.28 & 69.90 \\
VTB-PLIP~\cite{kdpar_VTB,kdpar_PLIP} & 63.96 & 57.30 & 70.01 & 72.56 & 70.55 & 65.99 & 59.56 & 71.09 & 74.86 & 72.27 \\
MambaPAR~\cite{kdpar_MambaPAR} & 62.04 & 51.45 & 61.26 & 73.16 & 65.88 & 59.57 & 46.49 & 58.86 & 67.12 & 61.46 \\
PromptPAR~\cite{kdpar_PromptPAR} & 59.63 & 51.22 & 65.23 & 67.94 & 65.62 & 70.93 & 65.50 & 76.86 & 78.40 & 77.00 \\
AAPAR~\cite{kdpar_AAPAR} & \textbf{67.06} & 58.74 & 67.41 & 78.94 & 72.06 & 70.48 & 65.58 & 73.86 & \textbf{82.18} & 77.19 \\
KGPAR~\cite{kdpar_KGPAR} & 50.00 & 42.16 & 57.69 & 57.43 & 57.08 & \textbf{71.96} & \textbf{66.15} & 76.07 & 80.11 & \textbf{77.49} \\
OTN-RWKV~\cite{kdpar_OTNRWKV} & 63.73 & 56.81 & 69.28 & 72.73 & 70.25 & 65.39 & 58.82 & 70.77 & 74.52 & 71.86 \\
SequencePAR~\cite{kdpar_SequencePAR} & 61.63 & 55.90 & 67.56 & 72.72 & 69.48 & 66.95 & 64.90 & 75.49 & 78.19 & 76.40 \\
UniPAR~\cite{kdpar_UniPAR} & 50.00 & 42.11 & 57.88 & 57.22 & 57.05 & 54.48 & 46.03 & 63.23 & 60.34 & 60.78 \\
PFM-VEPAR~\cite{kdpar_PFMVEPAR} & 50.02 & 40.98 & 57.24 & 57.15 & 56.72 & 55.67 & 49.60 & 67.35 & 62.05 & 63.80 \\
\midrule
Ours (\textit{w/o} KD) & 61.55 & 53.86 & 66.55 & 70.79 & 67.78 & 67.27 & 59.37 & 70.94 & 75.24 & 72.27 \\
Ours (\textit{w/} KD) & 63.31 & \textbf{60.30} & \textbf{76.02} & 71.80 & \textbf{73.05} & 68.82 & 64.92 & \textbf{77.35} & 77.24 & 76.59 \\
\bottomrule
\end{tabular}
\end{table*}

\subsection{Ablation Study}

\textbf{Distillation losses.} With the same backbone and supervised objective, we compare no distillation, each loss alone, and all three together per input setting, tuning active weights per configuration (Table~\ref{CAResults}).

Compared with label supervision alone, each distillation loss improves instance F1 when used on its own, with the largest gain from feature distillation. The student trained with all three losses achieves the highest F1 in both settings, reaching 88.90\% with Event-only input and 89.29\% on EventPAR\textsubscript{miss}. The joint result exceeds that of each loss used alone, indicating that feature supervision, knowledge graph-guided per-attribute exemplar retrieval, and response supervision are complementary.

\begin{table}
\centering
\small
\caption{Ablation of the distillation losses on EventPAR and EventPAR\textsubscript{miss}.}
\label{CAResults}
\renewcommand{\arraystretch}{1.12}
\setlength{\tabcolsep}{4.2pt}
\resizebox{\columnwidth}{!}{
\begin{tabular}{c|cccc|ccccc}
\toprule
\rowcolor{gray!20}
\multicolumn{10}{c}{\textbf{Multimodal-to-Missing-Modality Distillation}} \\
\midrule
\rowcolor{gray!8}
\textbf{No.} & \textbf{Base} & \textbf{Fea-KD} & \textbf{Ret-KD} & \textbf{Res-KD}
& \textbf{mA} & \textbf{Acc} & \textbf{Prec} & \textbf{Recall} & \textbf{F1} \\
\midrule
1 & \cmark &        &        &        & 86.99 & 83.81 & 88.43 & 88.82 & 88.47 \\
2 & \cmark & \cmark &        &        & 88.92 & 85.10 & 89.21 & 89.59 & 89.27 \\
3 & \cmark &  & \cmark &  & 86.66 & 84.12 & 88.61 & 89.05 & 88.68 \\
4 & \cmark &        &        & \cmark & 87.50 & 84.52 & 88.91 & 89.20 & 88.91 \\
5 & \cmark & \cmark & \cmark & \cmark & 88.92 & 85.13 & 89.22 & 89.63 & \textbf{89.29} \\
\midrule[0.8pt]
\rowcolor{gray!20}
\multicolumn{10}{c}{\textbf{Multimodal-to-Event-Only Distillation}} \\
\midrule
\rowcolor{gray!8}
\textbf{No.} & \textbf{Base} & \textbf{Fea-KD} & \textbf{Ret-KD} & \textbf{Res-KD}
& \textbf{mA} & \textbf{Acc} & \textbf{Prec} & \textbf{Recall} & \textbf{F1} \\
\midrule
1 & \cmark &        &        &        & 85.73 & 83.11 & 87.91 & 88.52 & 88.05 \\
2 & \cmark & \cmark &        &        & 87.14 & 84.08 & 88.64 & 88.93 & 88.64     \\
3 & \cmark &  & \cmark &  & 85.92 & 83.51 & 88.29 & 88.58 & 88.28 \\
4 & \cmark &        &        & \cmark & 85.48 & 83.86 & 88.64 & 88.65  & 88.49      \\
5 & \cmark & \cmark & \cmark & \cmark & 87.05 & 84.53 & 88.94 & 89.15 & \textbf{88.90} \\
\bottomrule
\end{tabular}
}
\end{table}

\textbf{Student input modalities.} Undistilled missing-modality F1 (88.47\%) lies between RGB only (90.24\%) and Event only (88.05\%) in Table~\ref{event_repr}. Section~\ref{sec:method_transfer} compares sensors at fixed student weights.

\begin{table}
\center
\small
\caption{Recognition performance for different student inputs and distillation settings on EventPAR and EventPAR\textsubscript{miss}.}
\label{event_repr}
\resizebox{\columnwidth}{!}{
\begin{tabular}{l|ccccc}
\hline
\textbf{Student Networks}    & \textbf{mA} & \textbf{Acc} & \textbf{Prec} & \textbf{Recall} & \textbf{F1}  \\
\hline
RGB frame only   &90.89 &86.65 &90.06 &90.66 &90.24  \\
Event frame only  &85.73 &83.11 &87.91 &88.52 &88.05  \\

Missing Modalities ($w/o$ Distillation) & 86.99 & 83.81 & 88.43 & 88.82 & 88.47 \\

Missing Modalities ($w/$ Distillation) & 88.92 & 85.13 & 89.22 & 89.63 & 89.29 \\

\hline
\end{tabular}
}
\end{table}

\textbf{Distillation functions.} Table~\ref{tab:distill_distance} varies one distance function at a time while keeping the three reference weights fixed. Cosine distance is one minus cosine similarity. The Event-only student uses MSE to match exemplar scores, and the missing-modality student uses $L_1$ to match the retrieved prototypes. Across the eight Event-only configurations, instance F1 ranges from 88.73\% to 88.90\%, with the reference configuration performing best. On EventPAR\textsubscript{miss}, F1 ranges from 89.28\% to 89.31\%. Aligning teacher and student logits with cosine distance yields the highest F1, 0.02 percentage points above the MSE reference. The similar scores across these combinations suggest that the method is insensitive to the choice of distillation functions.

\begin{table}[t]
\centering
\caption{Instance F1 (\%) for different distillation loss functions on EventPAR and EventPAR\textsubscript{miss}.}
\label{tab:distill_distance}
\footnotesize
\setlength{\tabcolsep}{3pt}
\renewcommand{\arraystretch}{1.12}
\begin{tabular}{@{}llcccr@{}}
\toprule
\rowcolor{gray!8}
\textbf{Student} & \textbf{Varied term} & \textbf{Feature} & \textbf{Retrieval} & \textbf{Response} & \textbf{F1 (\%)} \\
\midrule
\multirow{8}{*}{Event only} & Reference & MSE & MSE & Smooth $L_1$ & \textbf{88.90} \\
\addlinespace[1pt]
 & \multirow{2}{*}{Feature} & $L_1$ & MSE & Smooth $L_1$ & 88.80 \\
 &  & Cosine & MSE & Smooth $L_1$ & 88.78 \\
\addlinespace[1pt]
 & \multirow{2}{*}{Retrieval} & MSE & $L_1$ & Smooth $L_1$ & 88.83 \\
 &  & MSE & Cosine & Smooth $L_1$ & 88.86 \\
\addlinespace[1pt]
 & \multirow{3}{*}{Response} & MSE & MSE & MSE & 88.82 \\
 &  & MSE & MSE & $L_1$ & 88.86 \\
 &  & MSE & MSE & Cosine & 88.73 \\
\midrule
\multirow{7}{*}{Missing} & Reference & MSE & $L_1$ & MSE & 89.29 \\
\addlinespace[1pt]
 & \multirow{2}{*}{Feature} & $L_1$ & $L_1$ & MSE & 89.29 \\
 &  & Cosine & $L_1$ & MSE & 89.28 \\
\addlinespace[1pt]
 & \multirow{2}{*}{Retrieval} & MSE & MSE & MSE & 89.29 \\
 &  & MSE & Cosine & MSE & 89.30 \\
\addlinespace[1pt]
 & \multirow{2}{*}{Response} & MSE & $L_1$ & $L_1$ & 89.30 \\
 &  & MSE & $L_1$ & Cosine & \textbf{89.31} \\
\bottomrule
\end{tabular}
\end{table}

\textbf{Distillation weights.} Table~\ref{tab:distill_weights} varies one weight at a time while keeping the reference loss functions fixed. With Event-only input, the reference configuration yields the highest instance F1 (88.90\%). F1 ranges from 88.71\% to 88.83\% across the other five configurations. On EventPAR\textsubscript{miss}, increasing the retrieval weight from 0.10 to 0.25 while holding the feature and response weights fixed raises instance F1 from 89.29\% to 89.30\%. F1 ranges from 89.26\% to 89.30\% across the four settings. This spread of 0.04 percentage points indicates low sensitivity to weight changes within the tested range.

\begin{table}[t]
\centering
\caption{Instance F1 (\%) on EventPAR and EventPAR\textsubscript{miss} when varying one distillation weight at a time with the loss functions held fixed.}
\label{tab:distill_weights}
\footnotesize
\setlength{\tabcolsep}{3pt}
\renewcommand{\arraystretch}{1.12}
\begin{tabular}{@{}llcccr@{}}
\toprule
\rowcolor{gray!8}
\textbf{Student} & \textbf{Varied term} & $\boldsymbol{w_f}$ & $\boldsymbol{w_{\mathrm{ret}}}$ & $\boldsymbol{w_r}$ & \textbf{F1 (\%)} \\
\midrule
\multirow{6}{*}{Event only} & Reference & 1000.00 & 1000.00 & 5.00 & \textbf{88.90} \\
\addlinespace[1pt]
 & \multirow{2}{*}{Feature} & 100.00 & 1000.00 & 5.00 & 88.71 \\
 &  & 300.00 & 1000.00 & 5.00 & 88.79 \\
\addlinespace[1pt]
 & \multirow{2}{*}{Retrieval} & 1000.00 & 300.00 & 5.00 & 88.82 \\
 &  & 1000.00 & 2000.00 & 5.00 & 88.83 \\
\addlinespace[1pt]
 & Response & 1000.00 & 1000.00 & 1.00 & 88.74 \\
\midrule
\multirow{4}{*}{Missing} & Reference & 1000.00 & 0.10 & 0.20 & 89.29 \\
\addlinespace[1pt]
 & Feature & 300.00 & 0.10 & 0.20 & 89.26 \\
\addlinespace[1pt]
 & Retrieval & 1000.00 & 0.25 & 0.20 & \textbf{89.30} \\
\addlinespace[1pt]
 & Response & 1000.00 & 0.10 & 0.50 & 89.28 \\
\bottomrule
\end{tabular}
\end{table}

\textbf{Distillation algorithms.} With the same paired-input teacher, student backbone, and 100 training epochs per setting, our students outperform L2D~\cite{kdpar_L2D}, ViTKD~\cite{kdpar_ViTKD}, and CRD~\cite{kdpar_CRD} in all four instance F1 comparisons (Table~\ref{tab:distill_algorithms}). On EventPAR, our students outperform CRD, the closest competitor, by 0.60 points with Event-only input and 0.54 points with missing modalities. The corresponding gains on Duke are 4.16 and 3.33 points. These results support combining attribute-specific exemplar supervision with feature and response matching and demonstrate the effectiveness of our distillation method.

\begin{table}[t]
\centering
\caption{Instance F1 (\%) of distillation algorithms on EventPAR and DukeMTMC-VID-Attribute.}
\label{tab:distill_algorithms}
\footnotesize
\setlength{\tabcolsep}{3pt}
\renewcommand{\arraystretch}{1.12}
\begin{tabular}{@{}lcccc@{}}
\toprule
\rowcolor{gray!8}
& \multicolumn{2}{c}{\textbf{EventPAR}} & \multicolumn{2}{c}{\textbf{DukeMTMC-VID-Attribute}} \\
\cmidrule(lr){2-3}\cmidrule(l){4-5}
\textbf{Algorithm} & \textbf{Event only} & \textbf{EventPAR\textsubscript{miss}} & \textbf{Event only} & \textbf{Duke\textsubscript{miss}} \\
\midrule
L2D~\cite{kdpar_L2D} & 87.33 & 87.95 & 40.23 & 42.89 \\
ViTKD~\cite{kdpar_ViTKD} & 88.23 & 88.65 & 67.14 & 73.04 \\
CRD~\cite{kdpar_CRD} & 88.30 & 88.75 & 68.89 & 73.26 \\
\midrule
Ours & \textbf{88.90} & \textbf{89.29} & \textbf{73.05} & \textbf{76.59} \\
\bottomrule
\end{tabular}
\end{table}

\subsection{Analysis of Multimodal Knowledge Transfer}
\label{sec:method_transfer}

\textbf{Correspondence with the paired teacher.} On 256 test samples drawn uniformly without replacement, we compare the fully distilled students with the teacher for the same pedestrian and with cross-sample means. We evaluate the Event-only student on events and the missing-modality student on each sensor. Metrics are mean token cosine similarity, mean absolute probability difference over 50 attributes, and top-exemplar agreement. Retrieval covers 2,796 positive sample--attribute pairs ($\Omega$) across 43 attributes with at least two positives each. The reference uses other positives for the same attribute. For $(i,a)$, student and teacher select slots $k^S_{ia}$ and $k^T_{ia}$. Their agreement is
\begin{equation}
 \mathrm{Agr}_{1}=\frac{100\%}{|\Omega|}
 \sum_{(i,a)\in\Omega}\mathrm{1}\!\left[k^S_{ia}=k^T_{ia}\right].
\label{eq:retrieval-agreement}
\end{equation}

\begin{figure}[t]
\centering
\includegraphics[width=\columnwidth]{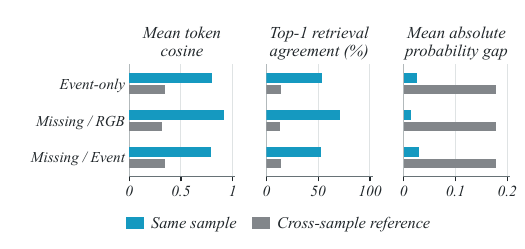}
\caption{Correspondence between the fully distilled students and the paired teacher. Blue bars compare outputs for the same sample. Gray bars show the cross-sample reference. Stronger correspondence gives higher feature similarity and retrieval agreement, and a smaller probability gap.}
\label{fig:full_transfer}
\end{figure}

For positive attributes, student--teacher top-exemplar agreement with Event only is 54.08\% for the same pedestrian versus 14.21\% across samples (Fig.~\ref{fig:full_transfer}). The mean absolute probability gap falls from 0.179 across samples to 0.026 for the same pedestrian. Within an attribute, the student thus distinguishes exemplars the teacher finds relevant to that pedestrian. Missing-modality same-sample agreement reaches 71.17\% with RGB and 52.40\% with events.

\begin{figure*}[t]
\centering
\includegraphics[width=0.9851\textwidth]{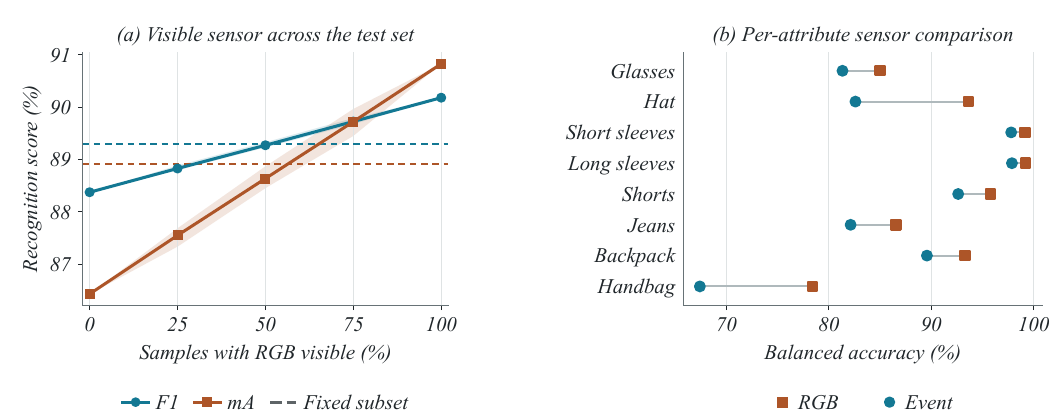}
\caption{Effect of the visible sensor on a fixed missing-modality student. Left, the solid curves show mean F1 and mA over 20 input assignments at each RGB fraction. Shading spans the observed range. The horizontal dashed lines show F1 and mA on the fixed EventPAR\textsubscript{miss}. Right, paired scores show balanced accuracy for each attribute on the same samples with RGB or Event visible.}
\label{fig:full_input}
\end{figure*}

\textbf{Visible-sensor sensitivity.} We evaluate the fixed missing-modality student on all 10,000 samples once per sensor. For each of 20 fixed random orderings, we vary the RGB fraction and use each sample's prediction from its assigned sensor (Fig.~\ref{fig:full_input}).

From 0\% to 100\% RGB, mean F1 rises from 88.38\% to 90.18\%. At 50\% RGB the student averages 89.27\% across 20 assignments. The same checkpoint reaches 89.29\% on the fixed EventPAR\textsubscript{miss} subset (Table~\ref{tab:distill_weights}). RGB improves balanced accuracy over events by 11.03 points for hats and 1.35 for short sleeves, indicating attribute-dependent sensor cues.

\textbf{Event frame density.} We measure density on the third event frame before resizing. It is the fraction of pixels for which at least one color channel is 32 or more intensity levels below the white background. We divide the test samples into three groups using the two training-set tertile cutoffs (30.74\% and 55.42\%), estimated from all 90,000 training samples. Instance F1 uses all 50 attributes. For subgroup mA, we average over the 48 attributes with both positive and negative examples in every group. We estimate 95\% confidence intervals (CIs) for F1 differences using 2,000 paired bootstrap resamples of the test samples.

All three methods have their lowest F1 on sparse frames (Table~\ref{tab:event_frame_density}). The Event-only student has the highest F1 in each group. Its lead over PARFormer is smallest in the sparse group, at 0.20 percentage points (95\% CI, $0.02$ to $0.36$). Paired supervision helps the student exploit the visible events, although the sparsest frames remain the most difficult for all three methods.

\begin{table}[t]
\centering
\caption{Event-only recognition by event frame density on EventPAR (mA and instance F1 in \%).}
\label{tab:event_frame_density}
\footnotesize
\setlength{\tabcolsep}{3pt}
\renewcommand{\arraystretch}{1.12}
\begin{tabular}{@{}lrrrrrrr@{}}
\toprule
\rowcolor{gray!8}
 & & \multicolumn{2}{c}{\textbf{VTB}} & \multicolumn{2}{c}{\textbf{PARFormer}} & \multicolumn{2}{c}{\textbf{Ours}} \\
\cmidrule(lr){3-4}\cmidrule(lr){5-6}\cmidrule(lr){7-8}
\textbf{Density} & \textbf{Samples} & mA & F1 & mA & F1 & mA & F1 \\
\midrule
Sparse & 3,363 & 89.58 & 82.68 & \textbf{91.15} & 82.91 & 90.24 & \textbf{83.11} \\
Medium & 3,357 & 84.74 & 91.46 & 85.71 & 91.55 & \textbf{85.91} & \textbf{91.91} \\
Dense & 3,280 & 78.21 & 91.18 & 78.68 & 91.28 & \textbf{79.16} & \textbf{91.77} \\
\bottomrule
\end{tabular}
\end{table}

\textbf{Event frame position.} We evaluate the same Event-only student five times on the same 10,000 test samples, each time using a single frame at a different position in filename order. Table~\ref{tab:event_frame_position} reports the F1 difference relative to the third frame ($\Delta$F1, in percentage points). The 95\% CI is the percentile interval for this difference from 2,000 paired bootstrap resamples of the 10,000 pedestrians. Changed (\%) is the percentage of the $10{,}000\times50$ binary attribute decisions that differ from the third frame at the same 0.45 threshold. F1 varies by 0.30 percentage points across the five positions. The third and fourth frames differ by 0.10 points before rounding, although 1.61\% of the attribute decisions change. A similar aggregate F1 on adjacent frames can therefore coexist with threshold crossings for individual attributes. Overall recognition accuracy and the consistency of a given pedestrian's predictions across frames capture different effects.

\begin{table}[t]
\centering
\caption{Effect of event frame position on the Event-only student on EventPAR.}
\label{tab:event_frame_position}
\footnotesize
\setlength{\tabcolsep}{3pt}
\renewcommand{\arraystretch}{1.12}
\begin{tabular}{@{}lrrrcr@{}}
\toprule
\rowcolor{gray!8}
\textbf{Frame} & \textbf{mA (\%)} & \textbf{F1 (\%)} & \textbf{$\Delta$F1} & \textbf{95\% CI} & \textbf{Changed (\%)} \\
\midrule
1 & 85.77 & 88.60 & $-0.30$ & $[-0.42,-0.17]$ & 2.20 \\
2 & 86.59 & 88.77 & $-0.13$ & $[-0.24,-0.01]$ & 1.64 \\
3 (ref.) & \textbf{87.05} & \textbf{88.90} & $0.00$ & $[0.00,0.00]$ & 0.00 \\
4 & 86.89 & 88.81 & $-0.10$ & $[-0.21,0.02]$ & 1.61 \\
5 & 86.78 & 88.64 & $-0.27$ & $[-0.40,-0.13]$ & 2.00 \\
\bottomrule
\end{tabular}
\end{table}
\subsection{Visualization}
\label{sec:method_vis}

\begin{figure*}[!tp]
\centering
\includegraphics[width=\textwidth]{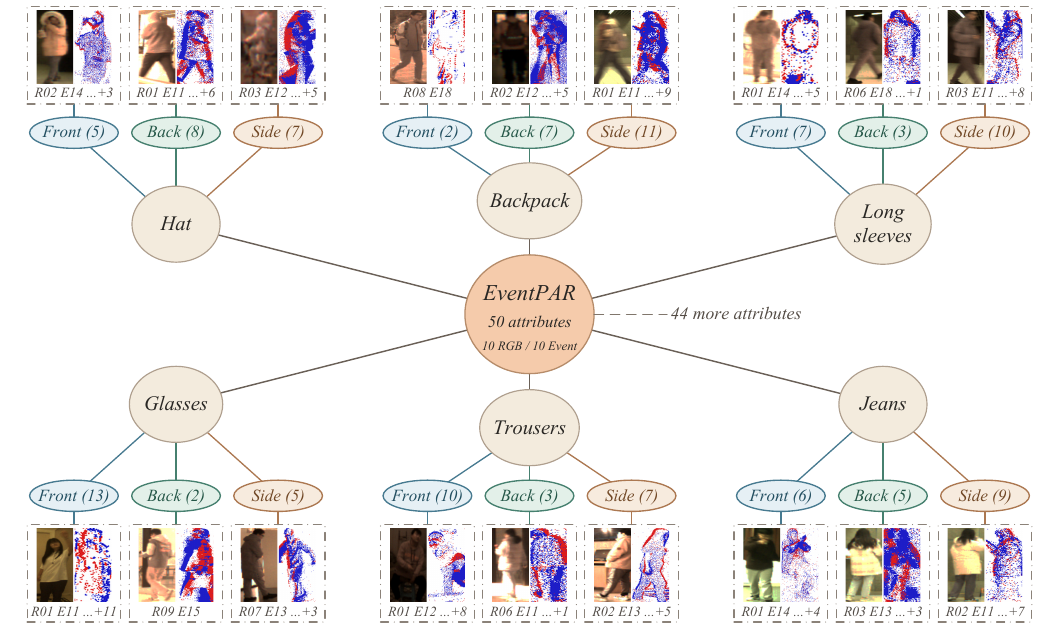}
\caption{Local structure of the EventPAR training graph. The six attributes shown are hat, backpack, long sleeves, glasses, trousers, and jeans. The dashed branch denotes the other 44. Parentheses give the number of exemplars with each viewpoint. R and E identify the individual RGB and event slots. Adjacent pictures come from different training samples. An ellipsis followed by $+n$ denotes $n$ omitted slots.}
\label{fig:kg_attribute_exemplars}
\end{figure*}

\begin{figure*}[!tp]
\centering
\includegraphics[width=\textwidth]{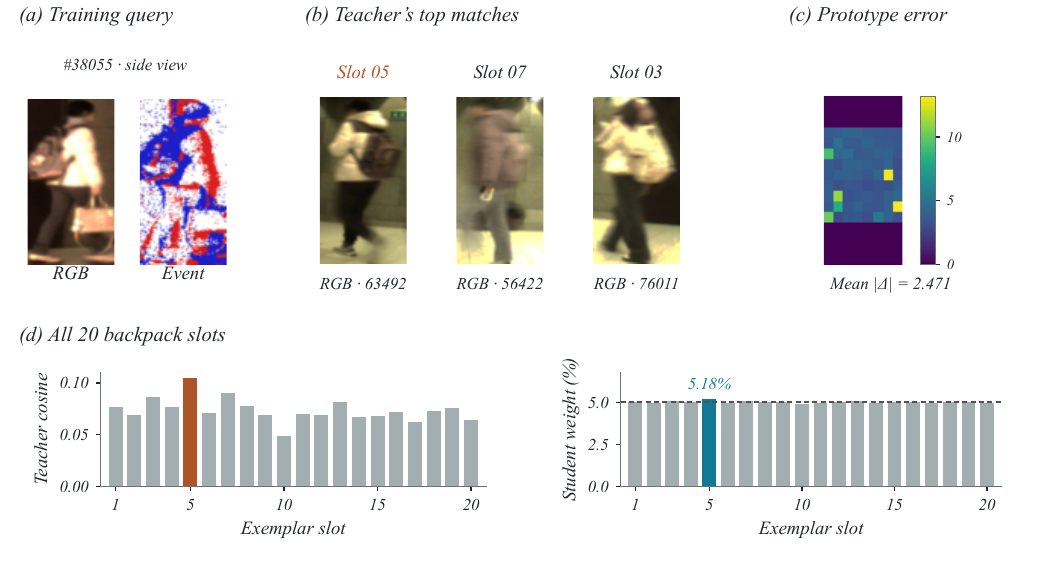}
\caption{Backpack retrieval for training sample 38055. (a) The teacher receives the RGB and event frames. The student receives the event frame. (b) The teacher's top match is the side-view RGB exemplar in slot 05 (sample 63492). (c) The heatmap gives the channel-averaged absolute prototype error at each patch. Including the class token gives a mean absolute error of 2.471. (d) The highlighted bars show the teacher's and student's shared first choice. The dashed line marks a uniform student weight of 5\%.}
\label{fig:kg_training_retrieval}
\end{figure*}

\begin{figure*}[!tp]
\centering
\includegraphics[width=0.90\textwidth]{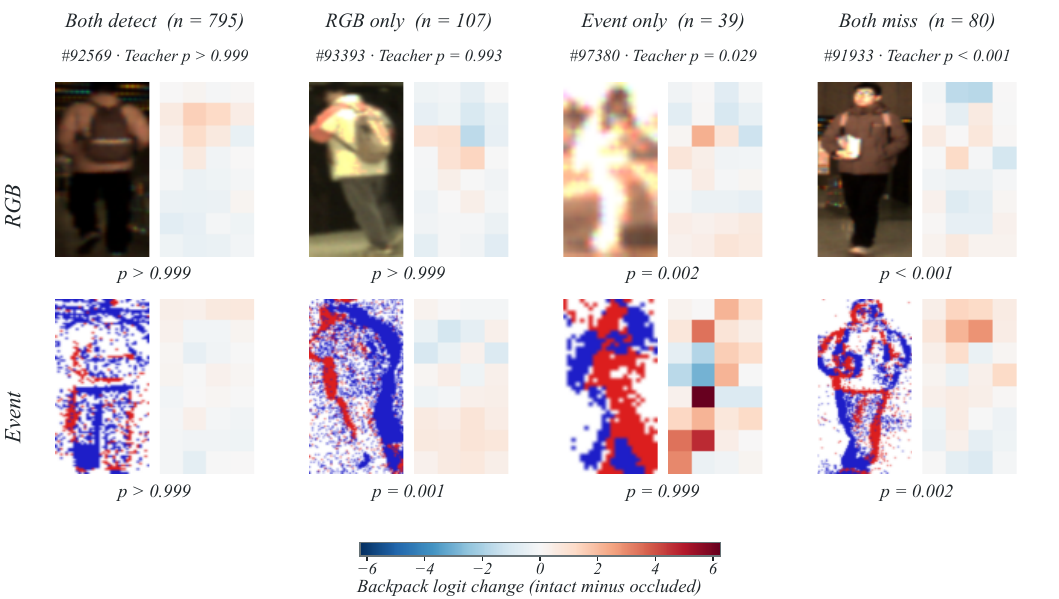}
\caption{Backpack predictions for four positive examples using the same student weights. Each cell shows the input (left) and its occlusion sensitivity (right). Red indicates that masking the region lowers the backpack logit, and blue indicates that it raises the logit. All maps share one scale. Counts give the number of positives in each group, and $p$ is the predicted probability.}
\label{fig:full_cases}
\end{figure*}

\textbf{Structure of the knowledge graph.} Figure~\ref{fig:kg_attribute_exemplars} shows the EventPAR graph used for distillation. Each of its 50 attributes links to 10 RGB frames and 10 event frames from 20 distinct positive training samples. A slot stores the $129\times768$ tokens of one frame, encoded by the frozen pretrained ViT-B/16 with the attribute's spatial mask. The 20 backpack exemplars comprise two front, seven back, and eleven side views. The drawing groups them by annotated viewpoint. Both networks score all 20 slots jointly, giving the teacher several visual references for the same attribute.

\textbf{Retrieval during distillation.} We replay backpack retrieval with the reference missing-modality student and its training graph (Fig.~\ref{fig:kg_training_retrieval}). The teacher sees both frames, and the student sees only the event frame. Both score each exemplar by averaging cosine similarity over corresponding tokens. The teacher selects the highest-scoring exemplar, and the student combines all 20 exemplars with softmax weights. During training it matches the teacher's prototype using mean absolute error. For the backpack attribute $a$, the weights in Fig.~\ref{fig:kg_training_retrieval}(d) are $\alpha_{ak}$ in Eq.~\eqref{eq:retrieved-prototype}. We illustrate a shared first choice from a fixed sample of 256 event-visible backpack positives in the training set, excluding all bank members. For side-view query 38055, the teacher and student both rank slot 05 first. The student assigns it 5.18\% of the weight, only slightly above the uniform 5\%, so multiple exemplars still contribute to the student prototype.

\textbf{Backpack recognition.} Among the 1,021 test samples labeled as carrying a backpack, the same missing-modality student detects the attribute in both views for 795 samples, in RGB alone for 107, and in Event alone for 39. It misses the backpack in both views for 80 samples. To show clear examples of all four outcomes, we select the sample at the 85th percentile of the smaller RGB and event probability margins to the decision threshold within each group (Fig.~\ref{fig:full_cases}).

For each visible input, we replace one $32\times32$ region at a time with the corresponding image-channel means and measure the change in the backpack logit. In the third column, the student assigns the backpack a probability of 0.999 with Event and 0.002 with RGB. The paired teacher assigns it 0.029. Here the event frame preserves evidence that the student's RGB prediction misses. The last column shows an example missed under both inputs. The teacher provides discriminative cues that can be learned from a single frame. The student's confidence still depends on the visible sensor, and an event frame can carry evidence of a backpack that is weak in the RGB view.

\subsection{Limitations Analysis}
\label{sec:limitations}
Our single-frame evaluation fixes the visible sensor for each sample. It leaves open how consistently the student would recognize a pedestrian's attributes if a sensor failed and later recovered within the same track. EventPAR provides real event recordings, and DukeMTMC-VID-Attribute uses simulated events. Recordings from a second real event sensor would help assess how well the learned representation transfers across devices.

The knowledge graph draws its exemplars from positive training annotations. On DukeMTMC-VID-Attribute, its bank contains 20 distinct training tracks for each of 30 of the 36 attributes. For \emph{running}, it contains only two. These two tracks offer limited coverage of the viewpoints and motion patterns that the teacher can use as references for this attribute.

\section{Conclusion}
\label{sec:conclusion}
We introduced a knowledge graph-guided distillation method that recognizes pedestrian attributes from a single RGB or event frame at inference. During training, a single-branch student learns the paired teacher's fused features, attribute-specific exemplar retrieval, and classification responses. On EventPAR, the student achieves the highest instance F1 among the methods compared in both settings, with 88.90\% for Event-only input and 89.29\% for missing modalities. On Duke, distillation improves instance F1 over the same student backbone trained without distillation by 5.28 and 4.32 percentage points, respectively.

\small{
\IEEEtriggeratref{49}
\bibliographystyle{IEEEtran}
\bibliography{reference}
}

\end{document}